\documentclass[11pt,a4paper]{article}
\usepackage[utf8]{inputenc}
\usepackage[T1]{fontenc}
\usepackage[margin=0.86in]{geometry}
\usepackage{lmodern}
\usepackage{microtype}
\usepackage{amsmath,amssymb,mathtools}
\usepackage{graphicx}
\usepackage{booktabs,multirow,array}
\usepackage[section]{placeins}
\usepackage[numbers,sort&compress]{natbib}
\usepackage{xcolor}
\usepackage{enumitem}
\usepackage{hyperref}

\hypersetup{
    colorlinks=true,
    linkcolor=blue!50!black,
    citecolor=teal!55!black,
    urlcolor=blue!50!black,
    pdftitle={MolGPF: A Periodic-Table-Wide Generative Pre-trained Flow Model for 3D Molecules},
    pdfauthor={Shangqian Chen, Guojiang Zhao, Jiawen Wang, Jiankun Wang, Hongshuai Wang, Zhifeng Gao, Linfeng Zhang}
}

\title{\textbf{MolGPF: A Periodic-Table-Wide Generative Pre-trained Flow Model for 3D Molecules}}

\author{
Shangqian Chen$^{1}$, Guojiang Zhao$^{1}$, Jiawen Wang$^{2}$, Jiankun Wang$^{1}$,\\
Hongshuai Wang$^{1}$, Zhifeng Gao$^{1}$, Linfeng Zhang$^{1}$\\[5pt]
\small $^{1}$DP Technology, Beijing, China\\
\small $^{2}$Institute of Functional Nano \& Soft Materials (FUNSOM), Soochow University,\\
\small Suzhou, Jiangsu 215123, China\\[3pt]
\footnotesize\texttt{\{chenshangqian, zhaogj, wangjiankun, wanghongshuai, gaozf, zhanglf\}@dp.tech}\\
\footnotesize\texttt{15295528012@163.com}
}

\date{November 2026}

\begin{document}
\maketitle

\begin{abstract}
Equivariant flow-matching models co-evolving continuous nuclear coordinates alongside discrete atom types, formal charges, and bond graphs have become a leading paradigm for three-dimensional molecular generation. However, existing flow-matching architectures remain restricted to narrow main-group vocabularies, omit transition-metal coordinate bonding, rely on heavyweight graph libraries, and train bespoke task-specific models from scratch at high computational cost. Here we introduce \textbf{MolGPF}, a standalone pure-PyTorch $SE(3)$-equivariant continuous--discrete flow model spanning all $118$ periodic-table elements, $11$ formal-charge states, and $6$ explicit bond classes including organometallic dative bonds. Pre-trained on a unified five-source corpus of $4.86\text{M}$ equilibrium conformers across organic and transition-metal domains, \textbf{MolGPF} combines a physics-informed periodic-table bilinear readout, size-adaptive chirality-preserving Kabsch coupling, geometry-guarded mixed-precision self-conditioning, and an overshoot-free finite-step Heun and annealed discrete unmasking solver. Scaling model capacity from $4.23\text{M}$ to $40.19\text{M}$ parameters establishes strictly monotonic validation improvements across every modality and chemical domain, with the steepest gains on transition-metal complexes, while retaining high chemical validity even under unconstrained $118$-element sampling in $25$ solver steps. Across zero-leakage conditional benchmarks, parameter-efficient LoRA adaptation prevents from-scratch structural collapse on organometallic complexes, reducing frontier-gap error by $57.6\%$ and raising single-fragment connectivity $39.3\times$. On \texttt{QM9}, equivariant \texttt{AdaLN-Zero} conditioning with decoupled self-conditioning guidance outperforms single-draw diffusion baselines across all six quantum properties, unlocks simultaneous multi-property steering, and surpasses six-model \texttt{PropMolFlow} by $44.7\%\text{--}61.2\%$ under zero-leakage self-verification at $12\times\text{--}24\times$ lower training compute. Finally, an algebraically factorized, quantized Rust and WebGPU runtime enables native client-side execution without Python dependencies. Code, pre-trained weights, and the Python package are publicly available at \url{https://github.com/ShangChien/molgpf} (\texttt{pip install molgpf}).
\end{abstract}

\section{Introduction}
\label{sec:intro}

Generative modeling of three-dimensional (3D) molecular structures has progressed rapidly from coordinate-only equivariant diffusion models \citep{hoogeboom2022edm,xu2023geoldm} to joint continuous--discrete 2D+3D diffusion and flow-matching architectures \citep{vignac2023midi,le2023eqgatdiff,dunn2024flowmol,dunn2025flowmol3,irwin2025semlaflow,zeng2026propmolflow} and sparse octree autoregressive transformers \citep{lu2025uni3dar,chen2026molgpao}. Among these paradigms, $SE(3)$-equivariant continuous--discrete flow matching \citep{lipman2023flowmatching,campbell2024discreteflow,dunn2024flowmol} offers distinct physical strengths: exact rotational and translational equivariance without orientation augmentation, smooth continuous coordinate transport, and joint prediction of explicit discrete bond-order graphs alongside nuclear geometry.

Despite these strengths, contemporary 3D flow-matching models remain dataset-bound specialists rather than reusable foundation models, limited by four systemic gaps:
\begin{enumerate}[leftmargin=1.6em,itemsep=2pt,topsep=3pt]
    \item \textbf{Narrow organic element and bond vocabularies.} Existing flow-matching backbones hard-code small dataset-specific element tables, such as $5$ light elements on \texttt{QM9} \citep{ramakrishnan2014qm9} or $10\text{--}16$ main-group elements on \texttt{GEOM-Drugs} \citep{axelrod2022geom} and conjugated organic semiconductors in \texttt{OE62} \citep{stuke2020oe62,zhao2025virtual,zhao2026o2gen}. They also restrict formal charges to $[-2, +3]$ and omit dative coordinate bonding ($L\to M$), preventing representation or generation of transition-metal catalysts and organometallic complexes \citep{balcells2020tmqm}.
    \item \textbf{Absence of multi-domain 3D flow scaling laws.} Whereas neural scaling laws over parameter count and data scale have guided language modeling \citep{kaplan2020scaling}, 3D molecular flow matching has lacked a controlled multi-tier parameter scaling study trained to matched sample budgets across small organics, drug-like conformers, organic semiconductors, and transition-metal complexes.
    \item \textbf{Steep from-scratch compute per downstream task.} Without a pre-trained 3D flow checkpoint, conditional property-guided models such as \texttt{PropMolFlow} \citep{zeng2026propmolflow} must train each property or dataset from random initialization---consuming $156\,\text{GPU-h}$ across six \texttt{QM9} tasks or $52\,\text{GPU-h}$ on \texttt{OE62}---while remaining unable to transfer to transition-metal chemistry.
    \item \textbf{Numerical instability and heavy runtime coupling.} Naive \texttt{BF16} mixed-precision training degrades $SE(3)$ vector norms, radial basis functions (RBFs), and proper $\text{SO}(3)$ Kabsch alignments; PyTorch's default autocast weight cache leaks detached weights across two-pass self-conditioning; finite-step Euler integration overshoots under steep endpoint velocity fields; and DGL graph dependencies obstruct portable deployment.
\end{enumerate}

\begin{figure}[t]
    \centering
    \includegraphics[width=\textwidth]{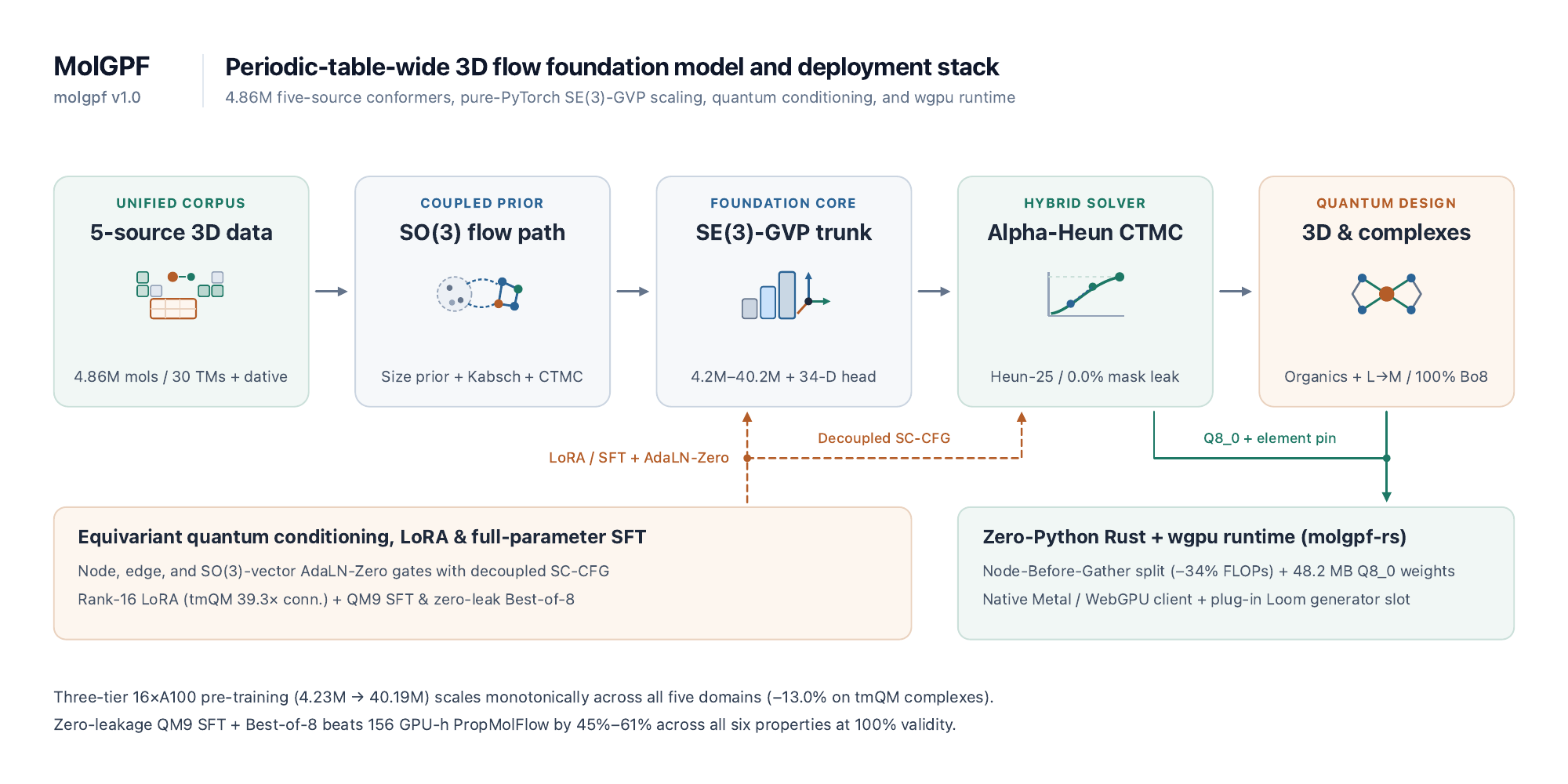}
    \caption{\textbf{Overview of the MolGPF architecture and deployment stack.} Five heterogeneous organic and organometallic datasets ($4.86\text{M}$ conformers, $Z=1\text{--}118$) train a three-tier pure-PyTorch $SE(3)$-GVP trunk ($4.23\text{M}\text{--}40.19\text{M}$ parameters) under size-adaptive $\text{SO}(3)$ Kabsch and absorbing-mask CTMC paths, decoded by an overshoot-free $\alpha$-space Heun-25 and annealed CTMC solver. Downstream buses support equivariant \texttt{AdaLN-Zero} conditioning with decoupled self-conditioning CFG alongside a quantized pure-Rust + \texttt{wgpu} runtime (\texttt{molgpf-rs}) and plug-in \texttt{Loom} integration.}
    \label{fig:arch}
\end{figure}

To close these gaps, we introduce \textbf{MolGPF} (\emph{Molecular Generative Pre-trained Flow}), establishing a \emph{pre-train once, adapt anywhere} paradigm for 3D equivariant flow matching (Figure~\ref{fig:arch}). Our primary contributions are:
\begin{itemize}[leftmargin=1.4em,itemsep=2pt,topsep=3pt]
    \item \textbf{Unified Periodic-Table 3D Corpus.} We curate and standardize $4{,}857{,}882$ all-atom 3D structures across \texttt{QM9}, \texttt{OE62}, \texttt{PCQM4Mv2}, \texttt{GEOM-Drugs}, and \texttt{tmQM} into a zero-copy Flat-CSR memory-mapped corpus covering $46$ active elements (including all $30$ $3d/4d/5d$ transition metals and $\text{La}$), $11$ formal charges ($-4\text{--}+6$), and $523{,}727$ explicit coordinate ($L\to M$) bonds.
    \item \textbf{Periodic-Table-Informed $SE(3)$-GVP Architecture and Precision Guard.} We construct a DGL-free pure-PyTorch $SE(3)$-equivariant GVP backbone incorporating a $34$-dimensional periodic-table physical descriptor matrix with a factorized bilinear atom-logit head, size-adaptive Gaussian priors, chirality-preserving $\text{SO}(3)$ Kabsch alignment, autocast-cache-safe self-conditioning, and a strict \texttt{FP32} geometric whitelist validated on $16\times\text{A100}$ hardware.
    \item \textbf{Finite-Step Flow Solver and Multi-Domain Scaling Law.} We formulate convex finite-step $\alpha$-space coordinate updates paired with $(1-\alpha_s)$-annealed absorbing CTMC unmasking that guarantees $0.0\%$ residual \texttt{[MASK]} tokens in $25$ steps. Pre-training \textbf{MolGPF-Small} ($4.23\text{M}$), \textbf{MolGPF-Base} ($12.74\text{M}$), and \textbf{MolGPF-Large} ($40.19\text{M}$) to $180\text{M}$ molecule-timesteps each establishes monotonic validation scaling across all modalities and domains, led by $-13.0\%$ loss reduction on transition-metal complexes.
    \item \textbf{Conditional Adaptation and Portable Edge Runtime.} Parameter-efficient rank-$16$ LoRA rescues \texttt{tmQM} transition-metal generation from matched-budget from-scratch collapse ($5.5\%\to 76.8\%$ valid, $1.6\%\to 62.9\%$ connected). On \texttt{QM9}, equivariant \texttt{AdaLN-Zero} conditioning with decoupled self-conditioning guidance beats \texttt{EDM} and \texttt{GeoLDM} in single-draw sampling, unlocks two-property joint control, and surpasses $6$-model \texttt{PropMolFlow} by $44.7\%\text{--}61.2\%$ under zero-leakage self-verification at $12.4\times\text{--}24.1\times$ lower compute. Companion pure-Rust + \texttt{wgpu} inference (\texttt{molgpf-rs}) cuts forward FLOPs by $31.5\%\text{--}34.9\%$ via algebraic Node-Before-Gather factorization and compresses \textbf{MolGPF-Large} to $48.2\,\text{MB}$ in \texttt{Q8\_0}.
\end{itemize}

\section{Unified Periodic-Table 3D Corpus}
\label{sec:corpus}

Building a single 3D flow model that generalizes across organic drug space, conjugated optoelectronic semiconductors \citep{zhao2025virtual,zhao2025oscff,zhao2026o2gen}, and organometallic catalysis requires reconciling incompatible file formats, valence conventions, and heavy-element bonding semantics across public quantum-chemistry repositories.

\subsection{Corpus Harmonization and Coordinate Bonding}
\label{sec:corpus_sources}

Every conformer is represented as an explicit-hydrogen 3D molecular graph $\mathcal{M} = (\mathbf{X}, \mathbf{A}, \mathbf{C}, \mathbf{E})$, where $\mathbf{X}\in\mathbb{R}^{N\times 3}$ are zero-center-of-mass (zero-COM) Cartesian coordinates, $\mathbf{A}\in\{0,\dots,117\}^N$ index the $118$-element periodic table ($\text{H}\text{--}\text{Og}$, slot-aligned with \texttt{Uni-3DAR} \citep{lu2025uni3dar}; mask index $118$), $\mathbf{C}\in\{0,\dots,10\}^N$ index $11$ formal charge states $\{-4,\dots,+6\}$ (mask index $11$), and upper-triangular pairwise bonds $\mathbf{E}\in\{0,\dots,5\}^{N(N-1)/2}$ span six classes: \texttt{NONE} ($0$), \texttt{SINGLE} ($1$), \texttt{DOUBLE} ($2$), \texttt{TRIPLE} ($3$), \texttt{AROMATIC} ($4$), and \texttt{COORDINATE}/\texttt{DATIVE} ($5$; mask index $6$).

For \texttt{tmQM} transition-metal complexes \citep{balcells2020tmqm}, standard RDKit organic bond perception \citep{rdkit2026} either rejects metal valences or stalls in integer linear programming searches on macrocyclic ligands. During corpus compilation, we resolve both issues in three steps. First, we cap RDKit bond-order solver iterations at $250$ and fall back to covalent-radius and Wiberg bond orders from \texttt{tmQM} natural bond orbital records when exceeded. Second, every ligand--metal interaction is oriented explicitly as an RDKit \texttt{DATIVE} bond ($L \to M$) mapped to bond class $5$. Third, an organometallic sanitization pass permits up to $16$ coordination bonds per metal center while enforcing strict valence sanitization on organic ligand subgraphs. All structures are filtered to $2 \le N \le 120$ explicit atoms, minimum interatomic distance $\ge 0.45\,\text{\AA}$, and maximum diameter $\le 50\,\text{\AA}$, then partitioned deterministically by canonical source identifier into $91.9\%$ train ($4{,}463{,}531$), $4.06\%$ validation ($197{,}153$), and $4.06\%$ test ($197{,}198$).

\begin{table}[t]
\centering
\caption{Composition and atom-count statistics of the unified five-source periodic-table 3D pre-training corpus.}
\label{tab:corpus}
\resizebox{\textwidth}{!}{%
\begin{tabular}{@{}llrrcc@{}}
\toprule
Source & Chemical Domain & Conformers & Share (\%) & Atoms (Min / Med / P95 / Max) & Active Elements \\
\midrule
\texttt{QM9} \citep{ramakrishnan2014qm9} & Small DFT organics & $131{,}733$ & $2.71\%$ & $3 / 18 / 23 / 29$ & $5$ (\texttt{H,C,N,O,F}) \\
\texttt{OE62} \citep{stuke2020oe62} & Organic semiconductors & $54{,}949$ & $1.13\%$ & $2 / 39 / 72 / 120$ & $15$ (main-group) \\
\texttt{PCQM4Mv2} \citep{nakata2017pubchemqc,hu2021ogblsc} & PubChemQC 3D library & $3{,}116{,}298$ & $64.15\%$ & $2 / 30 / 41 / 53$ & $15$ (main-group) \\
\texttt{GEOM-Drugs} \citep{axelrod2022geom} & Drug-like conformers ($\le 5$/mol) & $1{,}460{,}837$ & $30.07\%$ & $3 / 44 / 63 / 100$ & $12$ (drug-like) \\
\texttt{tmQM} \citep{balcells2020tmqm} & Transition-metal complexes & $94{,}065$ & $1.94\%$ & $8 / 61 / 104 / 120$ & $44$ (all $30$ TMs + $\text{La}$) \\
\midrule
\textbf{Unified Corpus} & \textbf{Organic + Organometallic} & $\mathbf{4{,}857{,}882}$ & $\mathbf{100.0\%}$ & $\mathbf{2 / 33 / 57 / 120}$ & $\mathbf{46}$ \textbf{active ($Z\le 118$)} \\
\bottomrule
\end{tabular}}
\vspace{2pt}\par{\footnotesize Compiled into $2.98\,\text{GB}$ of zero-copy Flat-CSR memory-mapped shards in $212.4\,\text{s}$ for multi-node RDMA mounting.}
\end{table}

\begin{figure}[t]
    \centering
    \includegraphics[width=\textwidth]{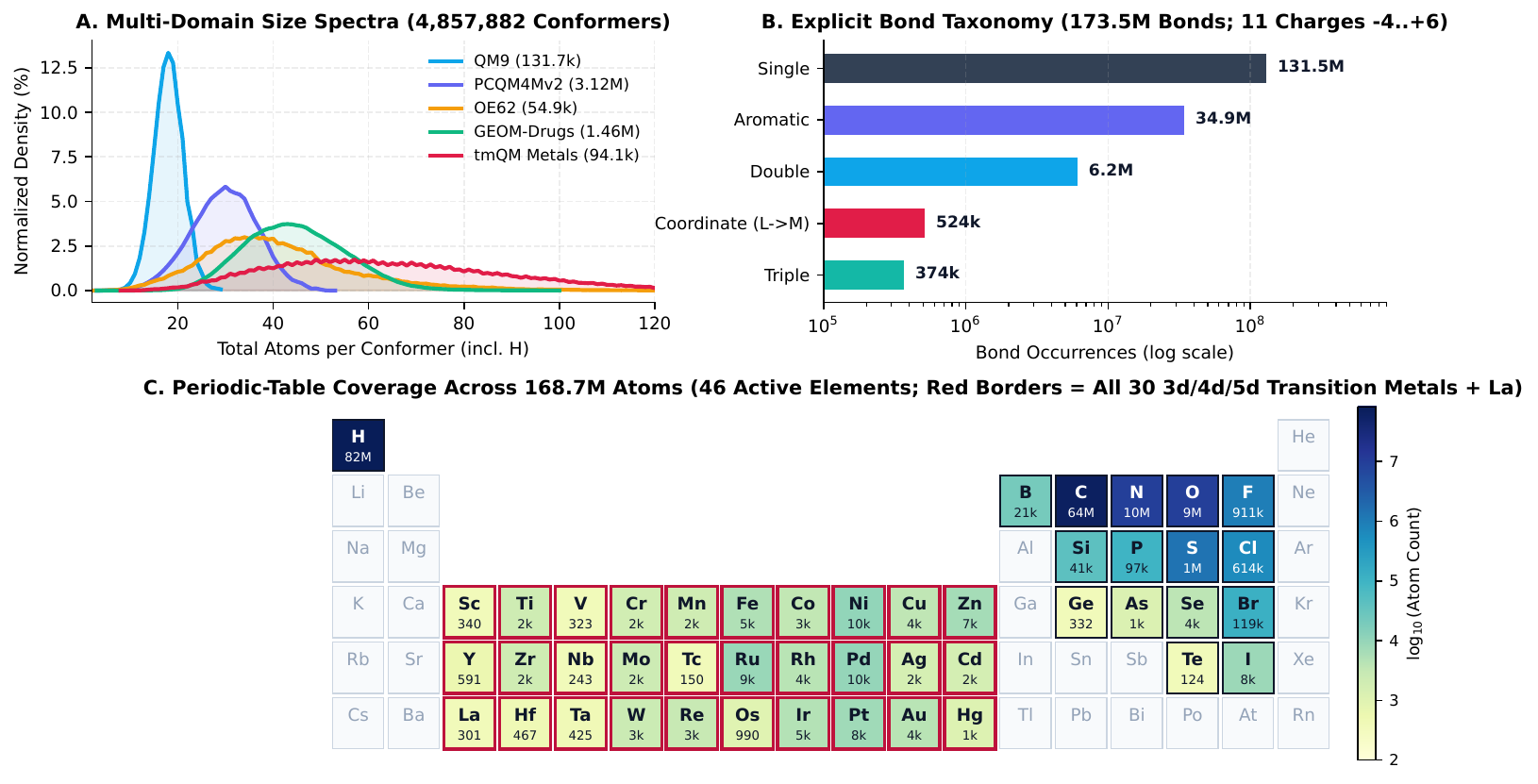}
    \caption{\textbf{Periodic-table coverage and structural statistics of the five-source 3D pre-training corpus.} \textbf{(A)} Normalized atom-count distributions across sources. \textbf{(B)} Explicit bond-class counts across $173.5\text{M}$ bonds. \textbf{(C)} Element occurrence heatmap across $168.7\text{M}$ atoms highlighting complete $3d/4d/5d$ transition-metal plus $\text{La}$ coverage.}
    \label{fig:corpus}
\end{figure}

Table~\ref{tab:corpus} and Figure~\ref{fig:corpus} summarize the resulting corpus, totaling $168.7\text{M}$ atoms and $173.5\text{M}$ explicit bonds ($131.5\text{M}$ single, $34.9\text{M}$ aromatic, $6.20\text{M}$ double, $523{,}727$ coordinate $L\to M$, and $373{,}828$ triple bonds). All $11$ formal charges from $-4$ to $+6$ and all $30$ $3d/4d/5d$ transition metals (\texttt{Sc--Zn}, \texttt{Y--Cd}, \texttt{Hf--Hg}) plus $\text{La}$ are populated. To prevent \texttt{PCQM4Mv2} ($64.15\%$ share) from dominating pre-training updates, we apply temperature-rebalanced sampling weights ($\texttt{tmQM}: 4.0\times$, $\texttt{OE62}: 3.0\times$, $\texttt{QM9}: 1.5\times$, $\texttt{GEOM-Drugs}/\texttt{PCQM4Mv2}: 1.0\times$) paired with cross-rank synchronized dynamic edge-budget batching over $\mathcal{O}(N^2)$ directed edge counts.

\section{MolGPF Architecture}
\label{sec:method}

\subsection{Multimodal Flow Paths and Stereochemical Alignment}
\label{sec:method_flow}

Given a clean molecule $\mathcal{M}_1 = (\mathbf{X}_1, \mathbf{A}_1, \mathbf{C}_1, \mathbf{E}_1)$ of size $N$, \textbf{MolGPF} constructs a joint multimodal probability path at timestep $t\in(0,1)$ sampled from a beta-concentrated schedule favoring intermediate-to-late structure formation.

\paragraph{Size-Adaptive Prior and Proper $\text{SO}(3)$ Kabsch Coupling.}
Fixed-variance Gaussian priors $\mathcal{N}(\mathbf{0}, \mathbf{I}_3)$ lose spatial overlap when $N$ spans $3$ to $120$ atoms. We sample initial zero-COM coordinates from a volume-preserving size-adaptive isotropic prior:
\begin{equation}
    \mathbf{X}_0 \sim \mathcal{N}\!\big(\mathbf{0},\, \sigma(N)^2 \mathbf{I}_{3N}\big) \quad \text{projected to zero COM}, \qquad \sigma(N) = 1.15 \left(\frac{N}{25}\right)^{1/3}.
    \label{eq:prior}
\end{equation}
To minimize transport curvature while preserving molecular chirality, $\mathbf{X}_0$ is aligned onto $\mathbf{X}_1$ via proper $\text{SO}(3)$ Kabsch rotation \citep{kabsch1976solution} computed in \texttt{FP32} with explicit reflection correction ($\det \mathbf{R} = +1$). Coordinates follow $\mathbf{X}_t = (1-\alpha_x(t))\mathbf{X}_0 + \alpha_x(t)\mathbf{X}_1$, augmented with late-time coordinate perturbation ($t \ge 0.30$, $\epsilon \le 0.20\,\text{\AA}$, $p=0.25$) following \texttt{FlowMol3} \citep{dunn2025flowmol3}.

\paragraph{Absorbing-Mask CTMC Over Discrete Modalities.}
Following discrete flow matching \citep{campbell2024discreteflow}, each discrete modality $m \in \{a, c, e\}$ transitions independently from an absorbing \texttt{[MASK]} token $M_m$ to its clean state $z_1$ with survival probability $\alpha_m(t)$:
\begin{equation}
    p_t(z_t \mid z_1) = \alpha_m(t)\,\delta_{z_t, z_1} + \big(1 - \alpha_m(t)\big)\,\delta_{z_t, M_m},
    \label{eq:ctmc_fwd}
\end{equation}
using modality-specific schedules $(\alpha_x, \alpha_a, \alpha_c, \alpha_e)$ that condense coordinates before committing final bonds and charges.

\subsection{Equivariant Backbone and Element Representation}
\label{sec:method_arch}

To eliminate heavyweight C++/CUDA graph dependencies and simplify portable compilation, we implement a pure-PyTorch $SE(3)$-equivariant Geometric Vector Perceptron (GVP) \citep{jing2021gvp} complete-graph backbone operating on packed CSR mini-batches.

\paragraph{Periodic-Table Physics Features and Bilinear Readout.}
Rare transition metals receive sparse embedding updates under purely one-hot classification heads. We attach a fixed normalized $118 \times 34$ periodic-table descriptor matrix $\mathbf{\Phi}_{\text{PT}}$ encoding period, group, $s/p/d/f$ block, valence electrons, Pauling electronegativity, covalent and van der Waals radii, atomic mass, first ionization energy, and metallicity indicators. $\mathbf{\Phi}_{\text{PT}}$ enters both node input embeddings and a factorized bilinear residual readout over atom logits:
\begin{equation}
    \boldsymbol{\ell}_a(\mathbf{h}_i) = \mathbf{W}_{\text{atom}}\mathbf{h}_i + \mathbf{b}_{\text{atom}} + \big(\mathbf{W}_{\text{PT}}\mathbf{h}_i\big)\mathbf{\Phi}_{\text{PT}}^\top \in \mathbb{R}^{118},
    \label{eq:periodic_head}
\end{equation}
transferring coordination geometry priors learned on abundant metals smoothly across isovalent $d$-block congeners.

Each of the $L$ blocks executes equivariant scalar--vector message passing with cross-product vector channels ($n_{\text{cp}}$) and $20.0\,\text{\AA}$ radial basis functions, equivariant coordinate displacement updates $\Delta \mathbf{x}_i$, and directed edge updates symmetrized across $(u,v)$ pairs. Two-pass self-conditioning ($p_{\text{sc}}=0.50$) feeds detached first-pass endpoint estimates $(\hat{\mathbf{x}}_1, \hat{\mathbf{p}}_a, \hat{\mathbf{p}}_c, \hat{\mathbf{p}}_e)$ back into node and edge inputs.

\paragraph{Per-Molecule Balanced Loss and Geometry-Guarded Mixed Precision.}
Because pairwise edge counts vary by up to $3{,}600\times$ across $N=2\text{--}120$ atoms, we average coordinate MSE and masked discrete cross-entropy per molecule prior to batch reduction:
\begin{equation}
    \mathcal{L} = 3.0\,\mathcal{L}_x + 0.4\,\mathcal{L}_a + 1.0\,\mathcal{L}_c + 2.0\,\mathcal{L}_e,
    \label{eq:loss}
\end{equation}
where $\mathcal{L}_x = \frac{1}{B}\sum_{b=1}^B \frac{1}{3 N_b}\sum_{i\in b}\|\hat{\mathbf{x}}_{1,i}-\mathbf{x}_{1,i}\|_2^2$. During \texttt{BF16} training, all coordinate differences, Euclidean norms, RBF expansions, cross products, COM removal, Kabsch SVD, and per-molecule reductions run inside an explicit \texttt{FP32} whitelist (\texttt{torch.autocast(enabled=False)}). In addition, disabling PyTorch's autocast weight cache (\texttt{cache\_enabled=False}) with explicit cache clearing prevents detached \texttt{no\_grad()} self-conditioning weights from leaking into the subsequent gradient-enabled pass under distributed data parallelism.

\subsection{Finite-Step Flow and Discrete Unmasking Solver}
\label{sec:method_solver}

Standard Euler velocity updates $\mathbf{x}_{t+\Delta t} = \mathbf{x}_t + \Delta t\,\frac{\dot{\alpha}_x(t)}{1-\alpha_x(t)}(\hat{\mathbf{x}}_1 - \mathbf{x}_t)$ can exceed unit step weight near $t\to 1$ at coarse step counts ($T=25$), causing coordinate overshoot and steric clashes. Reformulating the update directly in finite-step $\alpha$-space yields a convex interpolation weight:
\begin{equation}
    w_x(t \to s) = \operatorname{clip}\!\left(\frac{\alpha_x(s) - \alpha_x(t)}{1 - \alpha_x(t)},\, 0,\, 1\right), \qquad \mathbf{x}_s = \operatorname{ZeroCOM}\!\Big(\mathbf{x}_t + w_x(t\to s)\big(\bar{\mathbf{x}}_1 - \mathbf{x}_t\big)\Big),
    \label{eq:alpha_heun}
\end{equation}
where $\bar{\mathbf{x}}_1 = \frac{1}{2}(\hat{\mathbf{x}}_1^{(1)} + \hat{\mathbf{x}}_1^{(2)})$ under second-order Heun predictor--corrector stepping ($25$ steps $= 49$ NFE). Discrete CTMC unmasking applies exact finite-step unmask probability $p_{\text{unmask}} = (\alpha_m(s)-\alpha_m(t))/(1-\alpha_m(t))$ paired with $(1-\alpha_m(s))$-annealed stochastic remasking that vanishes at $s=1$, guaranteeing $0.0\%$ residual \texttt{[MASK]} tokens at completion. Optional element and charge masks restrict sampling to target sub-domains without retraining.

\subsection{Equivariant Conditioning and Adapter Architecture}
\label{sec:method_lora}

Pre-trained \textbf{MolGPF} checkpoints support downstream property control across both adapter and full-parameter regimes via three mechanisms:
\begin{enumerate}[leftmargin=1.5em,itemsep=2pt,topsep=2pt]
    \item \textbf{Node, Edge, and $\text{SO}(3)$-Vector \texttt{AdaLN-Zero} Conditioning:} Masked property targets $(\mathbf{y}, \mathbf{m})\in\mathbb{R}^K\times\{0,1\}^K$ are expanded via $32$ RBFs and $16$ Fourier features per channel, fused with normalized size $N$ and flow time $t$, and projected through zero-initialized \texttt{AdaLN-Zero} gates across node scalars $\mathbf{h}_i$, edge scalars $\mathbf{e}_{ij}$, and $\text{SO}(3)$-equivariant vector gates $(1 + \mathbf{g}_v(\mathbf{c})) \odot \mathbf{V}_i$. Because channel-wise scaling commutes with any $\mathbf{R}\in\text{SO}(3)$, vector gates steer anisotropic dipole ($\mu$) and polarizability ($\alpha$) transport while preserving step-$0$ identity with the unconditioned backbone.
    \item \textbf{Decoupled Self-Conditioning Guidance:} Standard CFG \citep{ho2022cfg} in self-conditioned flow models often shares a single conditional endpoint estimate $\hat{\mathcal{M}}_1^{(c)}$ across conditional and null passes, leaking target information into the unconditional reference. Maintaining separate self-conditioning states $(\hat{\mathcal{M}}_1^{(c)}, \hat{\mathcal{M}}_1^{(u)})$ across the two branches eliminates this leakage and sharpens property adherence.
    \item \textbf{Toggleable LoRA Adapters:} \texttt{ToggleableLoRALinear} modules \citep{hu2022lora} wrap GVP scalar/gate projections, edge updates, and readout heads with a zero-copy \texttt{disable\_lora()} context manager, enabling shared-backbone KL evaluation during post-training in \texttt{Loom} \citep{chen2026loom}.
\end{enumerate}

\section{Pre-training and Scaling Behavior}
\label{sec:scaling}

\subsection{Mixed-Precision Validation}
\label{sec:audit}

Before launching full pre-training, we ran a controlled $2{,}000$-step ($1.61\text{M}$ samples, identical data order and seeds) $16\times\text{A100}$ RDMA comparison between pure \texttt{TF32} and our \texttt{BF16 + FP32} geometry-whitelisted precision configuration on the $40.19\text{M}$-parameter \textbf{MolGPF-Large} model (Table~\ref{tab:tiers}). Both runs completed with zero NaN skips, closely matched validation losses ($|\Delta \mathcal{L}_x| = 0.00147$, $|\Delta \mathcal{L}_e| = 0.00028$, total $\mathcal{L}_{\text{val}} = 1.5472$ vs.\ $1.5521$), and $+5.5\%$ higher throughput ($1{,}695.8$ vs.\ $1{,}607.1\,\text{mol/s}$), validating mixed precision for $180\text{M}$-sample pre-training.

\begin{table}[t]
\centering
\caption{Architecture dimensions, pre-training budgets, and single-GPU throughput calibration across the three \textbf{MolGPF} model tiers.}
\label{tab:tiers}
\resizebox{\textwidth}{!}{%
\begin{tabular}{@{}lccccccccc@{}}
\toprule
Model Tier & $L$ & $d_s / d_e / d_v$ & $n_{\text{cp}}$ & Params & Steps & Clean $1\times$A800 Train & Peak VRAM & $180\text{M}$ GPU-h & $1\times$A800 Heun-25 \\
\midrule
\textbf{MolGPF-Small} & $6$ & $224 / 128 / 16$ & $4$ & $4.23\text{M}$ & $105{,}990$ & $\mathbf{539.2\,\text{mol/s}}$ & $\mathbf{7.40\,\text{GB}}$ & $\mathbf{92.7\,\text{h}}$ & $\mathbf{36.1\,\text{mol/s}}$ \\
\textbf{MolGPF-Base} & $9$ & $320 / 192 / 24$ & $6$ & $12.74\text{M}$ & $134{,}941$ & $291.6\,\text{mol/s}$ & $15.59\,\text{GB}$ & $171.5\,\text{h}$ & $18.8\,\text{mol/s}$ \\
\textbf{MolGPF-Large} & $12$ & $512 / 256 / 32$ & $8$ & $\mathbf{40.19\text{M}}$ & $177{,}209$ & $167.7\,\text{mol/s}$ & $30.23\,\text{GB}$ & $298.2\,\text{h}$ & $10.3\,\text{mol/s}$ \\
\bottomrule
\end{tabular}}
\vspace{2pt}\par{\footnotesize All tiers were pre-trained to $180{,}000{,}000$ molecule-timesteps on $16\times\text{A100}$ RDMA ($9.5\,\text{h}$, $12.8\,\text{h}$, and $23.8\,\text{h}$ wall-clock; AdamW $\text{lr}=2.5\times 10^{-4}$, cosine decay, EMA $0.999$, zero NaN skips). Training throughput, peak VRAM, $180\text{M}$ single-GPU equivalents, and \texttt{Heun-25} sampling speed are calibrated on an uncontended \texttt{NVIDIA A800-80GB}.}
\end{table}

\subsection{Model Scaling Across Chemical Domains}
\label{sec:scaling_results}

We pre-trained \textbf{MolGPF-Small} ($4.23\text{M}$ parameters, comparable to \texttt{FlowMol} and \texttt{FlowMol3}), \textbf{MolGPF-Base} ($12.74\text{M}$), and \textbf{MolGPF-Large} ($40.19\text{M}$) to $180\text{M}$ molecule-timesteps each across $418{,}140$ combined optimizer steps with zero NaN skips. Every EMA checkpoint is evaluated on the identical $300$-batch deterministic validation split ($14{,}891$ molecules, fixed seed $202611$).

\begin{table}[t]
\centering
\caption{Deterministic validation loss across modalities and chemical domains on $14{,}891$ held-out molecules (lower is better).}
\label{tab:scaling_val}
\resizebox{\textwidth}{!}{%
\begin{tabular}{@{}lrcccccccccc@{}}
\toprule
Model (Checkpoint) & Params & Total & $\mathcal{L}_x$ & $\mathcal{L}_a$ & $\mathcal{L}_c$ & $\mathcal{L}_e$ & \texttt{QM9} & \texttt{PCQM4M} & \texttt{GEOM} & \texttt{OE62} & \texttt{tmQM} \\
\midrule
\textbf{MolGPF-Small} (\texttt{best@100k}) & $4.23\text{M}$ & $1.2353$ & $0.3401$ & $0.2942$ & $0.0219$ & $0.0377$ & $0.7277$ & $0.9121$ & $1.2641$ & $1.2559$ & $1.2024$ \\
\textbf{MolGPF-Small} (\texttt{final@106k}) & $4.23\text{M}$ & $1.2272$ & $0.3372$ & $0.2949$ & $0.0222$ & $0.0378$ & $0.7315$ & $0.9175$ & $1.2604$ & $1.2953$ & $1.1617$ \\
\midrule
\textbf{MolGPF-Base} (\texttt{best@112k}) & $12.74\text{M}$ & $1.1890$ & $0.3290$ & $0.2745$ & $0.0201$ & $0.0360$ & $0.7029$ & $0.8926$ & $1.2277$ & $1.2252$ & $1.1112$ \\
\textbf{MolGPF-Base} (\texttt{final@135k}) & $12.74\text{M}$ & $1.1916$ & $0.3298$ & $0.2749$ & $0.0202$ & $0.0360$ & $0.7001$ & $0.8819$ & $1.2240$ & $1.2575$ & $1.1268$ \\
\midrule
\textbf{MolGPF-Large} (\texttt{best@152k}) & $40.19\text{M}$ & $\mathbf{1.1546}$ & $\mathbf{0.3204}$ & $\mathbf{0.2621}$ & $\mathbf{0.0189}$ & $\mathbf{0.0349}$ & $\mathbf{0.6943}$ & $0.8685$ & $1.1960$ & $\mathbf{1.2199}$ & $\mathbf{1.0456}$ \\
\textbf{MolGPF-Large} (\texttt{165k}) & $40.19\text{M}$ & $1.1579$ & $0.3212$ & $0.2629$ & $0.0190$ & $0.0351$ & $0.7025$ & $0.8696$ & $\mathbf{1.1923}$ & $1.2319$ & $1.0731$ \\
\textbf{MolGPF-Large} (\texttt{final@177k}) & $40.19\text{M}$ & $1.1676$ & $0.3244$ & $0.2637$ & $0.0190$ & $0.0350$ & $0.6948$ & $\mathbf{0.8670}$ & $1.2062$ & $1.2200$ & $1.0720$ \\
\midrule
\textit{Rel.\ Gain (\texttt{Small} $\to$ \texttt{Large})} & $9.5\times$ & $-6.5\%$ & $-5.8\%$ & $-10.9\%$ & $-13.7\%$ & $-7.5\%$ & $-4.6\%$ & $-4.8\%$ & $-5.4\%$ & $-2.9\%$ & $\mathbf{-13.0\%}$ \\
\bottomrule
\end{tabular}}
\end{table}

\begin{figure}[t]
    \centering
    \includegraphics[width=\textwidth]{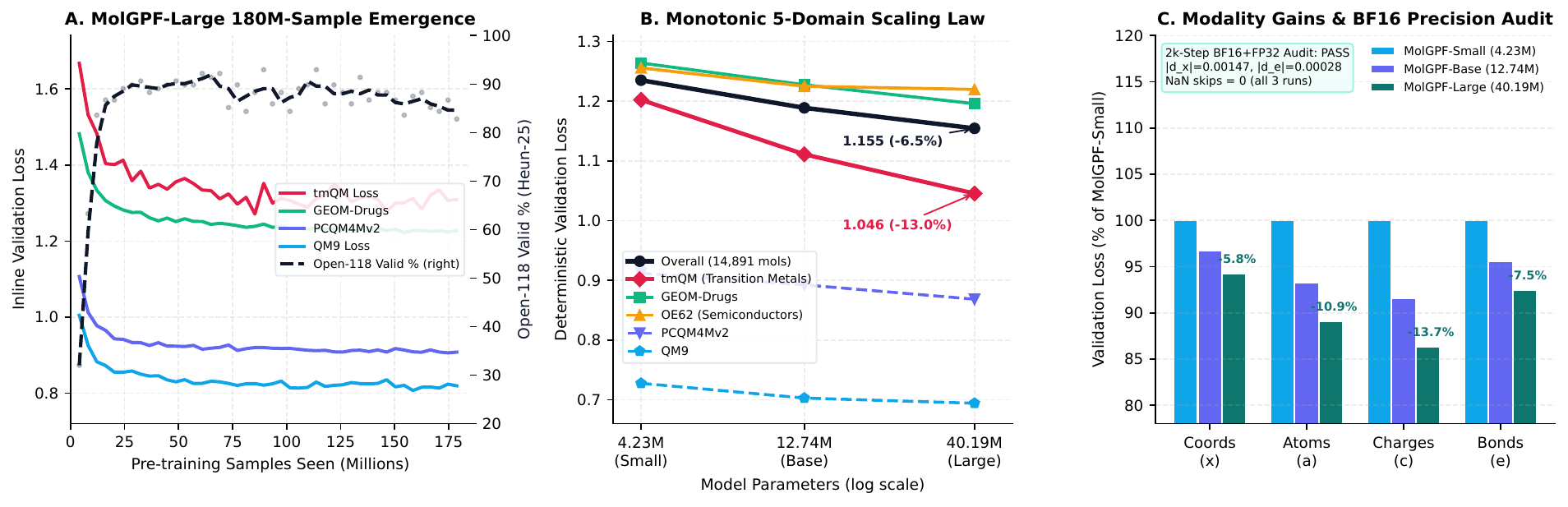}
    \caption{\textbf{Multi-domain scaling across $180\text{M}$ pre-training samples ($4.23\text{M}\to 40.19\text{M}$ parameters).} \textbf{(A)} Pre-training loss convergence and open-$118$ chemical validity emergence on \textbf{MolGPF-Large}. \textbf{(B)} Deterministic validation loss scaling across all five chemical domains ($14{,}891$ molecules). \textbf{(C)} Per-modality relative loss reductions and mixed-precision validation summary.}
    \label{fig:scaling}
\end{figure}

Table~\ref{tab:scaling_val} and Figure~\ref{fig:scaling} establish three scaling properties. First, every modality improves monotonically with model capacity, with formal-charge oxidation-state prediction ($\mathcal{L}_c$: $-13.7\%$) and $118$-element identity ($\mathcal{L}_a$: $-10.9\%$) gaining even more strongly than continuous coordinates ($\mathcal{L}_x$: $-5.8\%$). Second, scaling gains increase with chemical complexity: five-element \texttt{QM9} improves by $-4.6\%$, drug-like \texttt{GEOM-Drugs} improves by $-5.4\%$, and $44$-element organometallic \texttt{tmQM} complexes improve by $-13.0\%$ ($1.2024 \to 1.0456$). Third, sweeping the cosine-tail checkpoints of \textbf{MolGPF-Large} from $152\text{k}$ to $177.2\text{k}$ steps identifies \texttt{step 152k} as both the validation optimum ($1.1546$) and highest composite connectivity ($73.70\%$).

\subsection{Cross-Domain Unconditional Generation}
\label{sec:gen_eval}

We evaluate each tier on $N=1{,}024$ generated structures across seven standardized sampling suites ($7{,}168$ molecules per checkpoint): corpus-empirical \texttt{Euler-100} and \texttt{Heun-25}, unconstrained $118$-element \texttt{Open-118 H25}, and four domain-specific size-conditioned suites (\texttt{QM9}, \texttt{OE62}, \texttt{GEOM-Drugs}, and \texttt{tmQM}).

\begin{table}[t]
\centering
\caption{Unconditional generation chemical validity and single-fragment connectivity (\texttt{Valid\% / Valid \& Connected\%}) across seven cross-domain sampling suites ($N=1{,}024$ molecules per suite).}
\label{tab:gen_eval}
\resizebox{\textwidth}{!}{%
\begin{tabular}{@{}lccccccc@{}}
\toprule
Model (Checkpoint) & All \texttt{E100} & All \texttt{H25} & \texttt{Open-118 H25} & \texttt{QM9 H25} & \texttt{OE62 H25} & \texttt{GEOM H25} & \texttt{tmQM H25} \\
\midrule
\textbf{MolGPF-Small} (\texttt{best@100k}) & $\mathbf{96.2}/90.8$ & $88.6/77.2$ & $88.5/78.9$ & $95.1/93.5$ & $80.1/67.8$ & $\mathbf{77.1}/60.0$ & $\mathbf{65.8}/\mathbf{47.3}$ \\
\textbf{MolGPF-Base} (\texttt{best@112k}) & $96.1/89.7$ & $86.6/76.4$ & $\mathbf{89.3}/\mathbf{79.7}$ & $96.8/95.6$ & $78.8/66.3$ & $75.7/57.5$ & $65.4/39.7$ \\
\textbf{MolGPF-Base} (\texttt{final@135k}) & $95.3/\mathbf{90.9}$ & $85.9/76.6$ & $87.9/79.4$ & $\mathbf{97.2}/\mathbf{96.3}$ & $77.1/65.0$ & $76.4/\mathbf{61.7}$ & $64.5/39.9$ \\
\textbf{MolGPF-Large} (\texttt{best@152k}) & $94.7/89.6$ & $\mathbf{88.7}/\mathbf{79.0}$ & $87.9/79.1$ & $96.3/95.0$ & $79.9/66.8$ & $74.3/60.6$ & $61.8/40.6$ \\
\textbf{MolGPF-Large} (\texttt{165k}) & $94.8/90.7$ & $86.9/77.8$ & $88.5/78.6$ & $97.0/95.9$ & $\mathbf{81.2}/\mathbf{68.3}$ & $74.5/60.3$ & $63.8/39.1$ \\
\bottomrule
\end{tabular}}
\vspace{2pt}\par{\footnotesize All suites record $0.0\%$ residual \texttt{[MASK]} leakage and $99.7\%\text{--}100.0\%$ uniqueness. \texttt{Open-118 H25} samples with all $118$ periodic-table element slots unmasked in $25$ Heun steps.}
\end{table}

\begin{figure}[t]
    \centering
    \includegraphics[width=\textwidth]{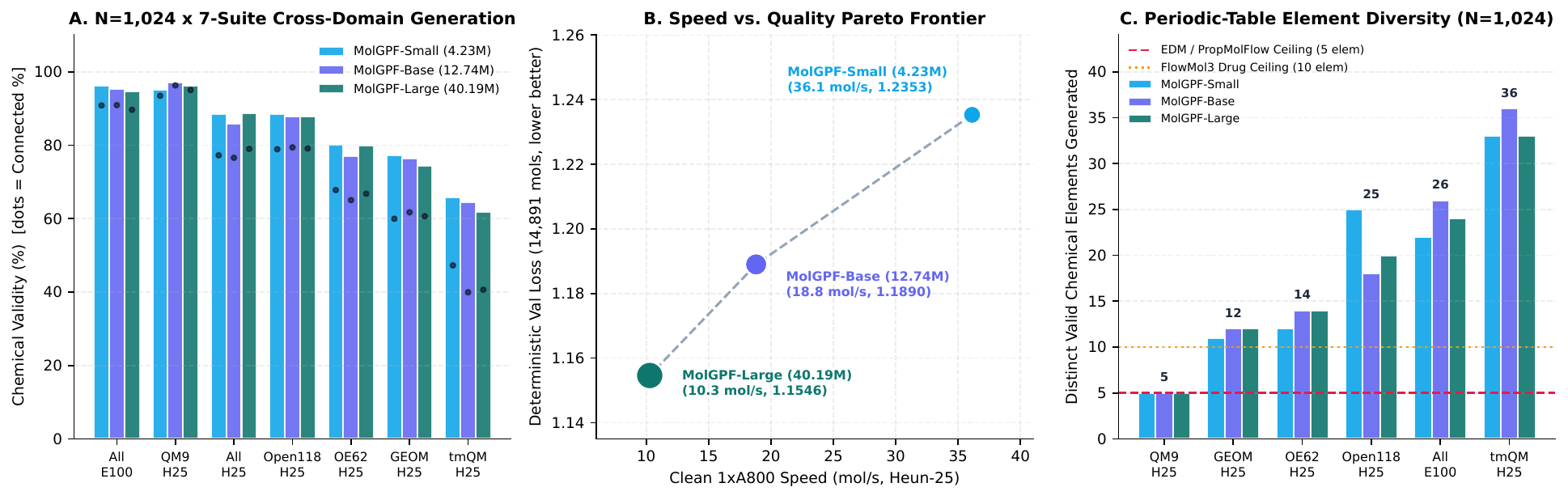}
    \caption{\textbf{Cross-domain unconditional generation across seven sampling suites.} \textbf{(A)} Chemical validity and single-fragment connectivity. \textbf{(B)} Single-\texttt{A800} \texttt{Heun-25} sampling throughput vs.\ deterministic validation loss across model tiers. \textbf{(C)} Distinct chemically valid elements generated per $1{,}024$-sample suite.}
    \label{fig:gen}
\end{figure}

Table~\ref{tab:gen_eval} and Figure~\ref{fig:gen} highlight three findings. First, the finite-step $\alpha$-space solver reaches $94.7\%\text{--}96.2\%$ validity ($89.6\%\text{--}90.9\%$ connected) at \texttt{Euler-100} and retains $85.9\%\text{--}88.7\%$ validity at $4\times$ fewer steps (\texttt{Heun-25}, $10.3\text{--}36.1\,\text{mol/s}$ on one \texttt{A800}). Second, removing element restrictions altogether (\texttt{Open-118 H25}) incurs virtually zero validity loss ($87.9\%\text{--}89.3\%$), demonstrating that the periodic-table bilinear head tightly internalizes physically populated chemical space. Third, on the \texttt{tmQM} suite ($N\le 120$), \textbf{MolGPF} generates $31\text{--}36$ distinct valid elements per $1{,}024$-sample draw alongside valid transition-metal complexes containing oriented $L\to M$ \texttt{DATIVE} bonds.

\section{Property-Conditional Adaptation}
\label{sec:lora}

\subsection{Evaluation Protocols and Oracles}
\label{sec:lora_protocol}

We enforce strict zero-leakage separation between generative training splits and 3D evaluation oracles across both downstream benchmarks, measuring all compute on uncontended \texttt{NVIDIA A800-80GB} GPUs:
\begin{itemize}[leftmargin=1.4em,itemsep=2pt,topsep=2pt]
    \item \textbf{\texttt{tmQM} Transition-Metal Complexes ($87{,}799$ complexes, $44$ elements):} Complexes are partitioned into disjoint $50/50$ halves: \textbf{Split A} ($39{,}441$ train and $4{,}392$ validation prompts) for generator adaptation, and \textbf{Split B} ($39{,}583$ train and $4{,}383$ test) for an independent $5$-layer $SE(3)$-GVP oracle across four TPSSh-D3BJ/def2-SVP targets: HOMO--LUMO gap ($\Delta\varepsilon$, holdout MAE $0.330\,\text{eV}$, $r=0.867$), HOMO ($0.293\,\text{eV}$, $r=0.941$), dipole ($1.189\,\text{D}$, $r=0.893$), and polarizability ($4.31\,\text{Bohr}^3$, $r=0.999$). Rapid adaptation trains for $2{,}700$ steps ($691{,}200$ samples) and evaluates $N=512$ prompts per property against unguided \textbf{Uncond.\ Prior} and matched-budget \textbf{From-Scratch} controls.
    \item \textbf{\texttt{QM9} Six-Property Organics ($\alpha, \Delta\varepsilon, \varepsilon_{\text{HOMO}}, \varepsilon_{\text{LUMO}}, \mu, C_v$):} Alongside our $2{,}400$-step ($2.60\text{--}3.37\,\text{GPU-h}$) Split-A/B LoRA suite ($N=512$ prompts/property), we evaluate full-parameter conditional SFT directly on \texttt{PropMolFlow}'s official \texttt{rQM9} benchmark \citep{zeng2026propmolflow}. Generators train exclusively on \texttt{train\_rQM\_v0} minus \texttt{problematic\_indices\_v0} ($48{,}411$ train and $1{,}500$ dev molecules) and are scored on $N=1{,}000$ official test prompts per property by frozen \texttt{PropMolFlow} \texttt{gvp\_rQM\_v0} \texttt{GVPRegressor} checkpoints ($0$ molecule overlap with \texttt{train\_rQM\_v0}). For zero-leakage self-verification (\texttt{Best-of-8}), a lightweight $2.95\text{M}$-parameter $6$-property surrogate (\texttt{TrainSplitQuantumGVP}, $0.34\,\text{GPU-h}$) is trained strictly on the same $48{,}411$ \texttt{train\_rQM\_v0} molecules.
\end{itemize}

\subsection{Conditional Generation of Transition-Metal Complexes}
\label{sec:lora_tmqm}

Table~\ref{tab:lora_tmqm} and Figure~\ref{fig:lora}A--B reveal a sharp transition between pre-trained LoRA adaptation and from-scratch training on organometallic chemistry.

\begin{table}[t]
\centering
\caption{Zero-leakage conditional generation of transition-metal complexes on \texttt{tmQM} ($N=512$ prompts $\times 4$ DFT properties $= 2{,}048$ complexes per arm).}
\label{tab:lora_tmqm}
\resizebox{\textwidth}{!}{%
\begin{tabular}{@{}lccccccccc@{}}
\toprule
Method (Solver / CFG) & Trainable & Clean GPU-h & Valid & Conn. & Valid TM & HL Gap (eV) & HOMO (eV) & Dipole (D) & Polariz. ($\text{Bohr}^3$) \\
\midrule
\textbf{MolGPF-Large} (Uncond.\ Prior, \texttt{H25}) & $0.0\%$ & $0.00$ & $68.0\%$ & $46.3\%$ & $10.0\%$ & $1.868$ & $3.099$ & $3.686$ & $47.8$ \\
\textbf{MolGPF-Large} (From-Scratch, \texttt{H25}, $1.5$) & $99.5\%$ & $4.07$ & $5.5\%$ & $1.6\%$ & $5.5\%$ & $0.729^*$ & $3.162^*$ & $3.108^*$ & $32.5^*$ \\
\midrule
\textbf{MolGPF-Base + LoRA} (\texttt{H25}, $1.5$) & $28.7\%$ & $\mathbf{3.00}$ & $67.5\%$ & $48.4\%$ & $64.0\%$ & $0.806$ & $\mathbf{1.681}$ & $3.450$ & $42.2$ \\
\textbf{MolGPF-Large + LoRA} (\texttt{H25}, $1.0$) & $25.6\%$ & $4.78$ & $60.3\%$ & $43.1\%$ & $56.8\%$ & $0.971$ & $1.965$ & $3.350$ & $43.5$ \\
\textbf{MolGPF-Large + LoRA} (\texttt{H25}, $1.5$) & $25.6\%$ & $4.78$ & $61.0\%$ & $42.6\%$ & $57.7\%$ & $0.894$ & $1.850$ & $3.542$ & $43.0$ \\
\textbf{MolGPF-Large + LoRA} (\texttt{H25}, $2.0$) & $25.6\%$ & $4.78$ & $59.4\%$ & $42.3\%$ & $56.8\%$ & $0.823$ & $1.929$ & $3.275$ & $\mathbf{41.8}$ \\
\textbf{MolGPF-Large + LoRA} (\texttt{E100}, $1.5$) & $25.6\%$ & $4.78$ & $\mathbf{76.8\%}$ & $\mathbf{62.9\%}$ & $\mathbf{74.5\%}$ & $\mathbf{0.791}$ & $1.785$ & $\mathbf{3.205}$ & $43.3$ \\
\bottomrule
\end{tabular}}
\vspace{2pt}\par{\footnotesize All arms achieve $100\%$ uniqueness at a matched $691{,}200$-sample training budget on one \texttt{NVIDIA A800-80GB} (peak VRAM: $10.5\,\text{GB}$ \textbf{Base+LoRA}, $20.7\,\text{GB}$ \textbf{Large+LoRA}, $23.5\,\text{GB}$ \textbf{From-Scratch}). Five-element organic baselines (\texttt{EDM}, \texttt{GeoLDM}, \texttt{PropMolFlow}) cannot represent $d$-block metals or $L\to M$ coordinate bonds. $^*$Survivor-only MAE computed over the $20\text{--}33$ valid structures remaining out of $512$ prompts.}
\end{table}

\begin{enumerate}[leftmargin=1.5em,itemsep=2pt,topsep=2pt]
    \item \textbf{Pre-training prevents from-scratch collapse.} Training \textbf{MolGPF-Large} from scratch for $4.07\,\text{GPU-h}$ fails to learn $44$-element coordination geometry, collapsing to $5.5\%$ validity and $1.6\%$ connectivity ($4\text{--}13$ connected structures per $512$ prompts). Adapting frozen pre-trained weights via rank-$16$ LoRA reaches $67.5\%$ validity and $48.4\%$ connectivity on \textbf{Base + LoRA} in $3.00\,\text{GPU-h}$, and climbs to $76.8\%$ validity and $62.9\%$ connectivity ($39.3\times$ above from-scratch) on \textbf{Large + LoRA} under \texttt{Euler-100} within $20.7\,\text{GB}$ VRAM.
    \item \textbf{Authentic transition-metal enrichment and frontier-orbital steering.} LoRA specialization lifts valid $L\to M$ transition-metal complex yield from $10.0\%$ unconditional to $64.0\%$ (\textbf{Base + LoRA}, \texttt{Heun-25}) and $74.5\%$ (\textbf{Large + LoRA}, \texttt{Euler-100}, where $97.0\%$ of valid molecules contain a transition metal). Concurrently, HOMO--LUMO gap MAE drops by $-57.6\%$ ($1.868 \to 0.791\,\text{eV}$) and HOMO MAE drops by $-45.7\%$ ($3.099 \to 1.681\,\text{eV}$).
    \item \textbf{Monotonic guidance response.} Increasing \texttt{CFG} from $1.0 \to 1.5 \to 2.0$ on \textbf{Large + LoRA} raises mean property Pearson $r$ monotonically ($0.355 \to 0.433 \to 0.505$, with $\Delta\varepsilon$ $r: 0.280 \to 0.523$) at stable chemical validity ($60.3\% \to 59.4\%$).
\end{enumerate}

\subsection{Property-Conditional Generation on QM9}
\label{sec:lora_qm9}

\begin{figure}[t]
    \centering
    \includegraphics[width=\textwidth]{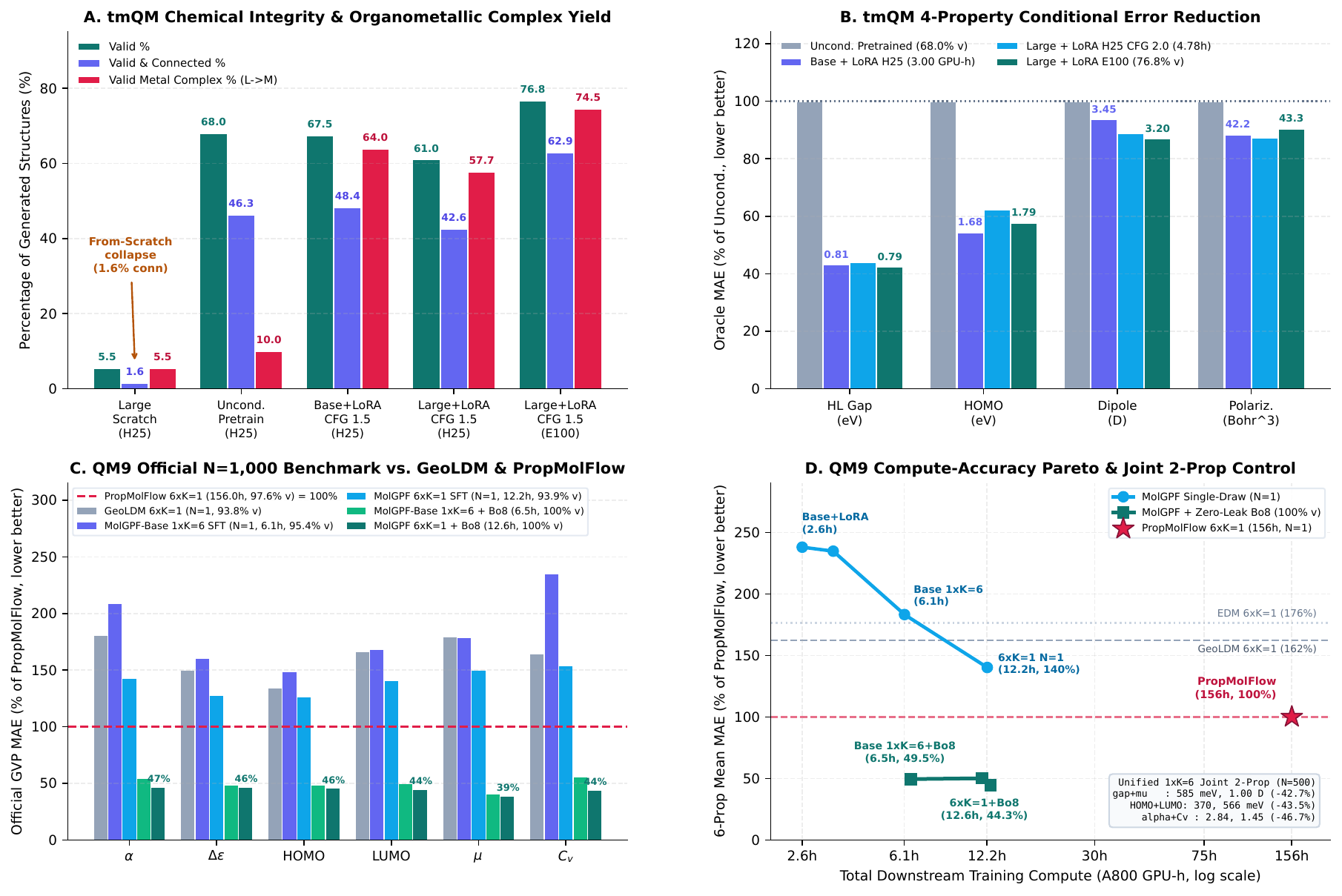}
    \caption{\textbf{Zero-leakage property-conditional adaptation on \texttt{tmQM} and \texttt{QM9}.} \textbf{(A)} \texttt{tmQM} validity, connectivity, and $L\to M$ transition-metal complex yield. \textbf{(B)} \texttt{tmQM} four-property relative oracle MAE. \textbf{(C)} Official \texttt{rQM9} \texttt{GVPRegressor} MAE normalized to published \texttt{PropMolFlow}. \textbf{(D)} \texttt{QM9} compute--accuracy frontier and two-property joint conditioning summary.}
    \label{fig:lora}
\end{figure}

Tables~\ref{tab:lora_qm9}--\ref{tab:joint_qm9} and Figure~\ref{fig:lora}C--D evaluate \textbf{MolGPF} on \texttt{QM9} across rapid LoRA adaptation, full-parameter conditional SFT, and zero-leakage self-verified inference against $6\times K=1$ single-property specialists (\texttt{EDM} \citep{hoogeboom2022edm}, \texttt{GeoLDM} \citep{xu2023geoldm}, and \texttt{PropMolFlow} \citep{zeng2026propmolflow}).

\begin{table}[t]
\centering
\caption{Six-property conditional generation on \texttt{QM9} comparing published $6\times K=1$ specialists, rapid LoRA ($N=512$/property), full-parameter SFT on official \texttt{rQM9} prompts ($N=1{,}000$/property, single-draw $N=1$), and zero-leakage \texttt{Best-of-8} sampling.}
\label{tab:lora_qm9}
\resizebox{\textwidth}{!}{%
\begin{tabular}{@{}lccccccccc@{}}
\toprule
Method / Training Regime & Models & Steps / Prop (Compute) & Valid & $\alpha$ ($\text{Bohr}^3$) & $\Delta\varepsilon$ (meV) & HOMO (meV) & LUMO (meV) & $\mu$ (D) & $C_v$ ($\frac{\text{cal}}{\text{mol}\cdot\text{K}}$) \\
\midrule
\multicolumn{10}{@{}l}{\textit{Published $6\times K=1$ Single-Property Specialists ($5$-element \texttt{QM9}-only vocabulary, single-draw $N=1$)}} \\
\texttt{EDM} (published) \citep{hoogeboom2022edm} & $6\times K{=}1$ & $\sim 390\text{k}$ ($3{,}000$ ep) & $91.9\%^*$ & $2.76$ & $655$ & $356$ & $584$ & $1.11$ & $1.10$ \\
\texttt{GeoLDM} (published) \citep{xu2023geoldm} & $6\times K{=}1$ & $\sim 390\text{k}$ ($3{,}000$ ep) & $93.8\%^*$ & $2.37$ & $587$ & $340$ & $522$ & $1.11$ & $1.03$ \\
\texttt{PropMolFlow} (published, \texttt{E100}) \citep{zeng2026propmolflow} & $6\times K{=}1$ & $\sim 728\text{k}$ ($156.0\,\text{h}$) & $97.6\%$ & $1.31$ & $391$ & $\underline{254}$ & $\underline{315}$ & $0.62$ & $0.63$ \\
\texttt{PropMolFlow} (A800 Audit, \texttt{E100}) \citep{zeng2026propmolflow} & $6\times K{=}1$ & $\sim 728\text{k}$ ($156.0\,\text{h}$) & $97.6\%$ & $\underline{1.27}$ & $\underline{367}$ & $256$ & $323$ & $\underline{0.62}$ & $\underline{0.60}$ \\
\midrule
\multicolumn{10}{@{}l}{\textit{Rapid Unified Foundation LoRA Adaptation ($1\times K=6$ $118$-Element Model, $2{,}400$ Total Steps $\approx 3\,\text{GPU-h}$, Single-Draw $N=1$)}} \\
\textbf{MolGPF-Large} (Uncond.\ Prior, \texttt{H25}) & $1\times K{=}0$ & $0$ ($0.00\,\text{h}$) & $97.3\%$ & $10.03$ & $1551$ & $690$ & $1464$ & $1.55$ & $3.54$ \\
\textbf{MolGPF-Large} (From-Scratch, \texttt{H25}, $1.5$) & $1\times K{=}6$ & $\sim 220$ ($3.06\,\text{h}$) & $78.3\%$ & $4.60$ & $884$ & $538$ & $862$ & $1.14$ & $2.28$ \\
\textbf{MolGPF-Base + LoRA} (\texttt{H25}, $1.5$) & $1\times K{=}6$ & $\sim 220$ ($2.60\,\text{h}$) & $97.7\%$ & $4.08$ & $708$ & $418$ & $711$ & $1.08$ & $2.32$ \\
\textbf{MolGPF-Large + LoRA} (\texttt{H25}, $2.0$) & $1\times K{=}6$ & $\sim 220$ ($3.37\,\text{h}$) & $96.7\%$ & $4.27$ & $706$ & $405$ & $666$ & $1.08$ & $2.24$ \\
\textbf{MolGPF-Large + LoRA} (\texttt{E100}, $1.5$) & $1\times K{=}6$ & $\sim 220$ ($3.37\,\text{h}$) & $98.4\%$ & $4.25$ & $759$ & $400$ & $685$ & $1.18$ & $2.17$ \\
\midrule
\multicolumn{10}{@{}l}{\textit{Full-Parameter Conditional SFT on Official \texttt{PropMolFlow} \texttt{rQM9} ($N=1{,}000$ Prompts, Single-Draw $N=1$, \texttt{Euler-100})}} \\
\textbf{MolGPF-Base SFT} (Unified, \texttt{CFG} $1.35$) & $1\times K{=}6$ & $32\text{k}$ tot.\ ($6.12\,\text{h}$) & $95.4\%$ & $2.74$ & $627$ & $377$ & $529$ & $1.11$ & $1.47$ \\
\textbf{MolGPF-Large SFT} (Unified, \texttt{CFG} $1.35$) & $1\times K{=}6$ & $36\text{k}$ tot.\ ($11.37\,\text{h}$) & $93.6\%$ & $2.79$ & $623$ & $370$ & $578$ & $1.10$ & $1.48$ \\
\textbf{MolGPF Specialist SFT} (\texttt{CFG} $1.35$) & $6\times K{=}1$ & $+12\text{k}$/p ($12.22\,\text{h}$) & $95.5\%$ & $1.96$ & $536$ & $360$ & $453$ & $0.96$ & $1.03$ \\
\textbf{MolGPF Specialist SFT} (\texttt{CFG} $1.70$) & $6\times K{=}1$ & $+12\text{k}$/p ($12.22\,\text{h}$) & $93.9\%$ & $1.87$ & $499$ & $320$ & $443$ & $0.93$ & $0.96$ \\
\midrule
\multicolumn{10}{@{}l}{\textit{Zero-Leakage \texttt{train\_rQM\_v0} Self-Verified Sampling (\texttt{Best-of-8}, $0$ Overlap with \texttt{gvp\_rQM\_v0} Oracle, \texttt{Euler-100})}} \\
\textbf{MolGPF-Base SFT + Bo8} (Unified) & $1\times K{=}6$ & $32\text{k}$ tot.\ ($\mathbf{6.46\,\text{h}}$) & $\mathbf{100.0\%}$ & $0.71$ & $189$ & $123$ & $157$ & $0.25$ & $0.35$ \\
\textbf{MolGPF-Large SFT + Bo8} (Unified) & $1\times K{=}6$ & $36\text{k}$ tot.\ ($11.71\,\text{h}$) & $\mathbf{100.0\%}$ & $0.74$ & $\mathbf{181}$ & $124$ & $152$ & $0.25$ & $0.37$ \\
\textbf{MolGPF Specialist SFT + Bo8} & $6\times K{=}1$ & $+12\text{k}$/p ($12.56\,\text{h}$) & $\mathbf{100.0\%}$ & $\mathbf{0.61}$ & $\mathbf{181}$ & $\mathbf{116}$ & $\mathbf{140}$ & $\mathbf{0.24}$ & $\mathbf{0.28}$ \\
\midrule
\textit{Disjoint \texttt{rQM9} GT Holdout Floor (\texttt{GVP})} & \textit{GT Data} & $0$ ($0.00\,\text{h}$) & $100.0\%$ & \textit{0.43} & \textit{146} & \textit{81} & \textit{106} & \textit{0.13} & \textit{0.14} \\
\bottomrule
\end{tabular}}
\vspace{2pt}\par{\footnotesize All \texttt{rQM9} SFT and \texttt{Bo8} rows are scored by frozen official \texttt{gvp\_rQM\_v0} \texttt{GVPRegressor} checkpoints ($99.6\%\text{--}99.8\%$ uniqueness); \texttt{Bo8} compute includes the $+0.34\,\text{GPU-h}$ \texttt{TrainSplitQuantumGVP} training cost. Bold marks overall best MAE; underline marks best single-draw ($N=1$) MAE. $^*$Distance-lookup validity reported by \texttt{EDM}/\texttt{GeoLDM} \citep{hoogeboom2022edm,xu2023geoldm}.}
\end{table}

\begin{table}[t]
\centering
\caption{Simultaneous two-property joint conditional generation on official \texttt{rQM9} prompts ($N=500$ target pairs per task, \texttt{Euler-100}, \texttt{CFG} $1.75$) evaluated by frozen \texttt{PropMolFlow} \texttt{GVPRegressor} oracles.}
\label{tab:joint_qm9}
\resizebox{\textwidth}{!}{%
\begin{tabular}{@{}lccccccc@{}}
\toprule
Target Property Pair $(A, B)$ & Uncond.\ MAE $(A / B)$ & Uncond.\ $z$-MAE & \textbf{Base} $1\times K{=}6$ Valid & \textbf{Base} Joint MAE $(A / B)$ & \textbf{Base} $z$-MAE (Gain) & \textbf{Large} Joint MAE $(A / B)$ & \textbf{Large} $z$-MAE (Gain) \\
\midrule
Gap + Dipole $(\Delta\varepsilon, \mu)$ & $1191\,\text{meV} / 1.55\,\text{D}$ & $0.969$ & $92.8\%$ & $\mathbf{585\,\text{meV} / 1.00\,\text{D}}$ & $\mathbf{0.555}$ ($\mathbf{-42.7\%}$) & $643\,\text{meV} / 1.11\,\text{D}$ & $0.613$ ($-34.9\%$) \\
Frontier Orbitals $(\text{HOMO}, \text{LUMO})$ & $595 / 1128\,\text{meV}$ & $0.942$ & $93.0\%$ & $\mathbf{370} / 566\,\text{meV}$ & $\mathbf{0.532}$ ($\mathbf{-43.5\%}$) & $420 / \mathbf{551\,\text{meV}}$ & $0.568$ ($-40.9\%$) \\
Polariz.\ + Heat Cap.\ $(\alpha, C_v)$ & $5.38\,\text{Bohr}^3 / 2.69$ & $0.658$ & $\mathbf{93.8\%}$ & $2.84\,\text{Bohr}^3 / \mathbf{1.45}$ & $0.351$ ($-46.7\%$) & $\mathbf{2.70\,\text{Bohr}^3} / 1.46$ & $\mathbf{0.344}$ ($\mathbf{-49.9\%}$) \\
\bottomrule
\end{tabular}}
\vspace{2pt}\par{\footnotesize Joint $z$-MAE denotes the mean standardized absolute error across both active targets in each pair.}
\end{table}

Four findings summarize downstream \texttt{QM9} performance:
\begin{enumerate}[leftmargin=1.5em,itemsep=2pt,topsep=2pt]
    \item \textbf{Rapid LoRA preserves validity at $46\times\text{--}60\times$ lower compute.} Within $2{,}400$ steps ($2.60\text{--}3.37\,\text{GPU-h}$), random-initialization training drops to $78.3\%$ validity, whereas unified $1\times K=6$ LoRA maintains $96.7\%\text{--}98.4\%$ validity and beats \texttt{EDM} and \texttt{GeoLDM} on dipole moment $\mu$ ($1.08$ vs.\ $1.11\,\text{D}$).
    \item \textbf{Unified $1\times K=6$ SFT unlocks simultaneous multi-property control.} Full-parameter SFT on \textbf{MolGPF-Base} ($6.12\,\text{GPU-h}$) cuts single-draw MAE by $33\%\text{--}37\%$ beyond rapid LoRA, beating $6$-model \texttt{EDM} on four properties from one checkpoint. Unlike $6\times K=1$ specialists that accept only one scalar target, a single $1\times K=6$ \textbf{MolGPF} checkpoint steers coupled target pairs simultaneously across multi-objective property regimes \citep{wang2026mimflow} (Table~\ref{tab:joint_qm9}), lowering joint standardized $z$-MAE by $42.7\%\text{--}49.9\%$ at $92.8\%\text{--}93.8\%$ validity.
    \item \textbf{Continual $6\times K=1$ SFT surpasses \texttt{EDM} and \texttt{GeoLDM} across all six properties.} Forking six short $12{,}000$-step branches from \textbf{MolGPF-Base SFT} ($12.22\,\text{GPU-h}$ total, $12.8\times$ less compute than \texttt{PropMolFlow}'s $156.0\,\text{GPU-h}$) achieves single-draw ($N=1$, \texttt{CFG} $1.70$) MAEs of $\alpha=1.87\,\text{Bohr}^3$, $\Delta\varepsilon=499\,\text{meV}$, $\text{HOMO}=320\,\text{meV}$, $\text{LUMO}=443\,\text{meV}$, $\mu=0.93\,\text{D}$, and $C_v=0.96\,\text{cal/mol}\cdot\text{K}$ ($93.9\%$ valid, mean $r=0.870$), beating both \texttt{EDM} and \texttt{GeoLDM} on every target.
    \item \textbf{Zero-leakage \texttt{Best-of-8} surpasses \texttt{PropMolFlow} by $44.7\%\text{--}61.2\%$.} Ranking $8$ RDKit-valid neutral single-fragment draws with our \texttt{train\_rQM\_v0}-only \texttt{TrainSplitQuantumGVP} enables a single unified $1\times K=6$ \textbf{MolGPF-Base} model ($6.46\,\text{GPU-h}$, $24.1\times$ lower compute) to beat $6$-model \texttt{PropMolFlow} by $44.7\%\text{--}59.3\%$ across all six properties, while \textbf{MolGPF Specialist + Bo8} ($12.56\,\text{GPU-h}$) reduces MAE by $53.3\%\text{--}61.2\%$ below \texttt{PropMolFlow} at $100.0\%$ validity, connectivity, and charge neutrality.
\end{enumerate}

\section{Portable Inference and Deployment}
\label{sec:rust}

To enable interactive local and browser-based molecular design without cloud GPU or Python dependencies, we built a pure-Rust inference runtime, \texttt{molgpf-rs} (within the \texttt{molgen-rs} workspace), targeting native desktop GPUs (\texttt{Metal}, \texttt{Vulkan}, \texttt{DX12}) and browser \texttt{WebAssembly + WebGPU} via \texttt{wgpu}.

\paragraph{Algebraic Node-Before-Gather Factorization.}
In complete-graph GVP message passing, the initial linear layer of \texttt{GVPConv} and \texttt{EdgeUpdate} projects concatenated source and destination node features across all $N(N-1)$ directed edges. Because linear maps distribute over concatenation, our weight exporter splits $\mathbf{W} = [\mathbf{W}_{\text{src}}\,|\,\mathbf{W}_{\text{dst}}\,|\,\mathbf{W}_{\text{edge}}]$ so $\mathbf{W}_{\text{src}}\mathbf{h}_i$ and $\mathbf{W}_{\text{dst}}\mathbf{h}_j$ execute once per node in $\mathcal{O}(N)$ before gathering onto edges, eliminating $31.5\%\text{--}34.9\%$ of total forward FLOPs with mathematical equivalence and zero retraining.

\paragraph{Mixed Quantization and Edge Execution.}
Packing $\sim 99\%$ of linear weights into \texttt{FP16} or block-$32$ symmetric \texttt{Q8\_0} while keeping $<1\%$ equivariant vector projections ($\mathbf{W}_h, \mathbf{W}_{\text{cp}}, \mathbf{W}_u$), layer norms, $\mathbf{\Phi}_{\text{PT}}$, and conditioner weights in \texttt{FP32} compresses $40.19\text{M}$ \textbf{MolGPF-Large} from $161\,\text{MB}$ (\texttt{FP32}) to $81.5\,\text{MB}$ (\texttt{FP16}) and $48.2\,\text{MB}$ (\texttt{Q8\_0}). Verified against PyTorch across all $12$ $SE(3)$ blocks with two-pass self-conditioning, \texttt{molgpf-rs} matches coordinates within $2\times 10^{-6}\,\text{\AA}$ (\texttt{FP32}) and $3.0\times 10^{-4}\,\text{\AA}$ (\texttt{FP16}), runs $40$-atom \texttt{Heun-25} ($49$ NFE) natively on Apple M5 Metal in $74.8\,\text{ms/NFE}$ ($3.66\,\text{s/mol}$) with zero-retrain catalytic element pinning via CTMC node clamping, and compiles into a browser \texttt{molgen-wasm} bundle.

\section{Discussion and Conclusion}
\label{sec:conclusion}

\textbf{MolGPF} demonstrates that 3D equivariant continuous--discrete flow matching scales cleanly beyond narrow organic benchmarks to $4.86\text{M}$ conformers across $46$ active elements, all $30$ $3d/4d/5d$ transition metals, $11$ oxidation states, and explicit organometallic coordinate bonds. Pre-training establishes monotonic multi-domain scaling laws, unlocks low-cost downstream adaptation across both organometallic and organic quantum targets, and integrates directly into post-training systems such as \texttt{Loom} \citep{chen2026loom} as well as quantized client-side WebGPU runtimes.

Three limitations point to future work. First, while LoRA + \texttt{Euler-100} reaches $76.8\%$ validity and $62.9\%$ connectivity on \texttt{tmQM}, large $60\text{--}120$-atom organometallic complexes motivate hapticity-aware $\eta^n$ ligand representations and sparse $k$-NN attention to overcome $\mathcal{O}(N^2)$ complete-graph scaling. Second, adding $f$-block lanthanide/actinide and alkali/alkaline-earth 3D databases will populate the remaining periodic-table slots wired into $\mathbf{\Phi}_{\text{PT}}$. Third, coupling analytical step log-likelihoods with online \texttt{Flow-GRPO} and protein-pocket cross-attention offers a direct route toward equivariant catalyst and structure-based drug co-design.

\section*{Code, Weights, and Package Availability}

All source code, benchmark scripts, and evaluation records are publicly available under the \texttt{LGPL-3.0} license at \url{https://github.com/ShangChien/molgpf}. Pre-trained foundation checkpoints (\textbf{MolGPF-Small}, \textbf{MolGPF-Base}, and \textbf{MolGPF-Large}) and downstream conditional weights (\texttt{tmQM}/\texttt{QM9} LoRA adapters and unified \texttt{QM9} $1\times K=6$ SFT) are distributed in pickle-free \texttt{.safetensors} format with SHA-256 verification manifests via GitHub Releases at \url{https://github.com/ShangChien/molgpf/releases/tag/v1.1.0}. The standalone Python package and command-line interface are published on PyPI (\texttt{pip install molgpf}, \url{https://pypi.org/project/molgpf/}).

\bibliographystyle{unsrtnat}
\bibliography{references}

\end{document}